\documentclass{article}

\usepackage{PRIMEarxiv}

\usepackage{algorithm}
\usepackage{algpseudocode}
\usepackage{amsmath,amssymb}

\usepackage{booktabs}
\usepackage{graphicx}
\usepackage{array}

\usepackage[utf8]{inputenc} 
\usepackage[T1]{fontenc}    
\usepackage{hyperref}       
\usepackage{url}            
\usepackage{booktabs}       
\usepackage{amsfonts}       
\usepackage{nicefrac}       
\usepackage{microtype}      
\usepackage{lipsum}
\usepackage{natbib}
\usepackage{fancyhdr}       
\usepackage{graphicx}       
\graphicspath{{media/}}     

\title{Setting, Topic, Target, and Goal: Modeling Contextual Applicability for Preference Memory Retrieval in LLM Agents}
\author{
  Tao Yu\thanks{Corresponding author: Tao Yu. Email: \href{mailto:yutao@redbearai.com}{\texttt{yutao@redbearai.com}}.} \\
  \texttt{yutao@redbearai.com}
  \And
  Deliang Wen \\
  \texttt{wendeliang@redbearai.com}
  \AND
  Ke Sun \\
  \texttt{sunke@redbearai.com}
  \And
  Yu Wang \\
  \texttt{wangyu@redbearai.com}
}

\begin{document}
\maketitle

\begin{abstract}
Long-term memory enables large language model (LLM) agents to retain
user preferences and personalize assistance across interactions.
However, a preference supported by historical dialogue may remain valid
while requiring different treatment as the recipient, task, or goal changes.
Preference retrieval therefore needs to account for both historical evidence
and the conditions under which a preference should guide the current
response. This study examines how explicitly representing these conditions
can improve contextual preference selection. We
introduce a framework for contextual preference applicability built
around four dimensions: setting, topic, target, and goal. The framework
connects historical context mapping, current-context identification,
and preference-use planning through a shared representation. It
specifies how preferences can be applied, restricted, omitted, or
resolved through clarification, providing an explicit interface
between memory retrieval and response generation. We evaluate
contextual preference selection on 756 CUPID instances using an
adapted protocol, comparing raw memory, evidence-based preference
retrieval, scene-guided preference retrieval, and raw memory augmented
with current-context identification. Scene-guided retrieval achieves
the highest precision and F1 among the four configurations: 60.24\%
and 56.78\%, respectively, improving over raw memory by 20.62 and
7.59 percentage points. It also achieves the lowest cross-context
mismatch rate, 3.97\%, in LLM-based diagnostics. Current-context
identification alone improves preference inference, while scene-guided
selection provides a stronger gain in precision and F1. These results
demonstrate the value of scene-guided preference selection for
contextually relevant retrieval. The accompanying reduction in recall
identifies a central design trade-off between contextual selectivity
and preference coverage.

\end{abstract}

\keywords{Preference Memory, Context Identification, Context-aware Retrieval, Contextual Applicability.}

\section{Introduction}
\label{sec:introduction}

Long-term memory enables large language model (LLM) assistants to draw on previous interactions when responding to new requests. Research on interactive memory examines how assistants extract, retrieve, and update information across conversations \cite{wu2025longmemeval}, while personalization benchmarks demonstrate the value of incorporating user histories into language understanding and generation \cite{salemi2024lamp}. In parallel, preference optimization provides methods for shaping model behavior from comparative judgments of responses \cite{rafailov2023dpo}. These advances make persistent personalization increasingly practical. A central challenge is determining when a particular user's stored preference should influence a new task, especially when the recipient, activity, or intended outcome has changed.

A useful distinction is between preference validity and contextual applicability. A preference may be supported by historical evidence without being suitable for every recipient, activity, or goal. Research on constructive choice and pragmatic reasoning motivates attending to task demands and the interpretation of an interaction \cite{bettman1998constructive,frank2012pragmatic}. For example, a user who prefers detailed explanations may benefit from derivations when learning an unfamiliar concept. During urgent troubleshooting, the preference may instead be realized by giving actionable steps first and explanations afterward. The preference remains valid while its realization adapts to the current goal.

Context-sensitive preference use is already an active research problem. PrefEval examines preference inference, retention, and following \cite{zhao2025prefeval}; CUPID evaluates inference and response alignment under context-dependent expectations \cite{kim2025cupid}. BenchPreS studies appropriate application and suppression across communication contexts \cite{yoon2026benchpres}, and RP-Reasoner treats selective memory integration as pragmatic reasoning \cite{feng2026rpeval}. Work on preference epistemic uncertainty additionally separates strategy selection from its execution when preferences become uncertain or are revised \cite{dey2026adaptive}. Building on these studies, we organize preference applicability around a shared context representation that links historical preference scopes to current interaction demands and response decisions.

We propose a representation comprising \emph{setting}, \emph{topic}, \emph{target}, and \emph{goal}. Setting describes the activity and interaction environment; topic identifies the content under consideration; target specifies relevant recipients or entities and their roles; and goal records the intended outcome and supported success conditions. These fields provide an operational schema for comparing historical preference scopes with a current request. Grounded in explicit context modeling \cite{dey2001context}, this representation makes historical scopes and current demands comparable along interpretable fields. Missing information remains unknown, and relevant details outside the schema should be retained rather than forced into a field.

\begin{figure*}[t]
    \centering
    \includegraphics[width=\textwidth]{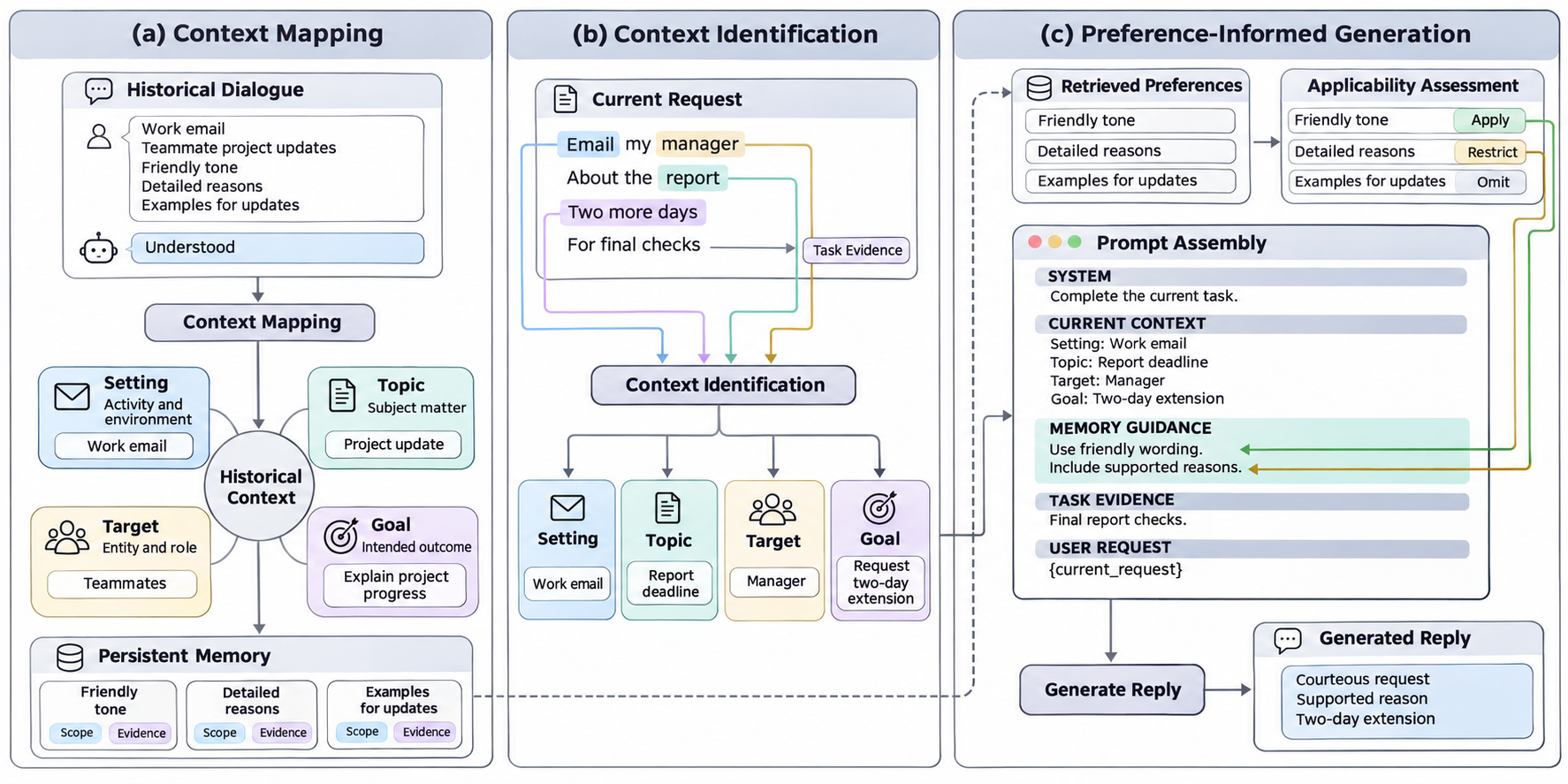}
    \caption{
    Overview of the proposed framework.
    (a) \textbf{Context Mapping} represents historical interactions through Setting, Topic, Target, and Goal, and stores preferences with their scopes and evidence.
    (b) \textbf{Context Identification} extracts the corresponding dimensions and task evidence from the current request.
    (c) \textbf{Preference-Informed Generation} assesses retrieved preferences and inserts applicable guidance into the generation prompt.
    In the example, friendly wording is applied, detailed reasons are restricted to supported information, and examples scoped to teammate updates are omitted.
    }
    \label{fig:framework}
\end{figure*}

Figure~\ref{fig:framework} illustrates the proposed pipeline from historical context mapping to current-context identification and preference-informed generation. In the example, preferences recorded during teammate project updates are reconsidered for an email to a manager about a deadline extension. Friendly wording remains applicable, detailed reasons are limited to supported task evidence, and examples scoped to teammate updates are omitted. The example shows how contextual information translates into concrete preference-use decisions.

The schema makes the assumptions behind applicability decisions explicit. Schema-driven dialogue state tracking provides a precedent for extracting semantic fields from dialogue \cite{lee2021schemaprompting}, and structured memory presentation can reduce cross-domain misuse \cite{hannoon2026structuredmemory}. Our decision interface distinguishes direct application, restricted application, omission, and clarification when unresolved uncertainty would materially affect the task. Clarification is motivated by its contribution to subsequent conversation \cite{zhang2025clarifying}. Because recalling a preference does not guarantee using it appropriately \cite{feng2026knowact,dey2026adaptive}, the framework separates context identification, applicability assessment, and response execution.

We evaluate preference retrieval on 756 CUPID instances across four configurations. Scene-guided retrieval achieves the highest precision (60.24\%) and F1 (56.78\%), improving over raw memory by 20.62 and 7.59 percentage points, respectively, and yields the lowest cross-context mismatch rate in LLM-based diagnostics. The results show the practical value of contextual selection while exposing a selectivity--coverage trade-off. This paper makes three contributions:
\begin{itemize}
    \item A four-dimensional context representation that links historical preference scopes to the setting, topic, target, and goal of the current interaction.
    \item A formal preference-use framework specifying applicability states, response-planning actions, and algorithms for inference, planning, and controlled contextual evaluation.
    \item A 756-instance retrieval study demonstrating precision and F1 gains from scene-guided selection, together with an analysis of coverage and contextual error patterns.
\end{itemize}

\section{Related Work}
\label{sec:related_work}

\subsection{Preference Learning and Personalized Alignment}
\label{sec:rw_personalization}

Preference learning provides mechanisms for shaping language model behavior from judgments of response quality. Direct Preference Optimization formulates this learning process through a preference-based objective without requiring an explicitly trained reward model \cite{rafailov2023dpo}. Personalized alignment introduces a further consideration: desirable behavior can differ across individuals. Kirk et al.\ discuss both the potential benefits and the appropriate bounds of adapting LLMs to individual users \cite{kirk2024bounds}. PersonalLLM operationalizes preference heterogeneity through a benchmark designed to evaluate adaptation to users with different latent preferences \cite{zollo2025personalllm}. These studies motivate distinguishing broadly preferred behavior from responses appropriate for a particular user.

History-based personalization and dynamic user modeling offer complementary approaches. LaMP evaluates personalized classification and generation using user profiles and retrieval augmentation \cite{salemi2024lamp}, while PrefEval examines preference inference, retention, and following across extended conversations \cite{zhao2025prefeval}. RLPA learns to infer and refine user profiles through interaction, using separate rewards for profile construction and profile-consistent responses \cite{zhao2025rlpa}. These approaches address the acquisition and use of individual information. Our framework distinguishes contextual applicability from preference revision: a stored preference may remain valid while its appropriate use changes with the current interaction. This distinction motivates representing current task demands explicitly alongside historical preferences.

Contextual preference evaluation provides a direct foundation for this setting. CUPID assesses whether models can infer preferences relevant to a new request from previous interactions \cite{kim2025cupid}, and BenchPreS examines whether stored preferences should be applied or suppressed across communication contexts \cite{yoon2026benchpres}. We build on these tasks by proposing an explicit context schema and a protocol for contrasting consequential and non-consequential contextual changes. The retrieval evaluation provides evidence for contextual selection, while the contrastive protocol defines a path to assessing subsequent response adaptation.

\subsection{Context Representation and Conversational Memory}
\label{sec:rw_context_memory}

Context-sensitive generation has foundations beyond persistent memory. Context-aware computing emphasizes making interaction-relevant information available to system behavior \cite{dey2001context}. In natural language generation, Dudy et al.\ argue that user intent and task context may be necessary for producing relevant outputs when they cannot be recovered from the source text alone \cite{dudy2021relevance}. Pragmatic reasoning similarly models interpretation through contextual alternatives and assumptions about informative communication \cite{frank2012pragmatic}. These perspectives motivate representing the current interaction explicitly, while not prescribing a unique set of contextual dimensions.

Dialogue state tracking offers a practical precedent for extracting explicit representations from conversation. Schema-driven prompting uses semantic fields and their descriptions to recover task-relevant user intentions from dialogue history \cite{lee2021schemaprompting}. Conversational memory research addresses the complementary problem of organizing historical information. MemoryBank supports long-term recall and updating, including the consolidation of information about users \cite{zhong2024memorybank}. Reflective Memory Management constructs memories at multiple conversational granularities and refines retrieval using cited evidence \cite{tan2025rmm}. LongMemEval further distinguishes indexing, retrieval, and reading as separate components of long-term memory systems \cite{wu2025longmemeval}.

These approaches establish that both representation and memory access influence downstream performance. Our focus is the representation of the current context at the interface between retrieved preferences and response decisions. We investigate setting, topic, target, and goal as a testable decomposition of this context. Controlled comparisons among structured, unstructured, and hybrid representations would help distinguish organization effects from automatic identification errors. Dimension-level ablations offer a complementary way to assess the information supplied by each field.

\subsection{From Memory Retrieval to Response Decisions}
\label{sec:rw_response_decisions}

Memory can support behavior through mechanisms beyond direct context injection. Generative Agents connects stored experiences, reflection, and planning to produce subsequent actions \cite{park2023generative}. This architecture establishes a broader precedent for translating retrieved information into behavior, although its objective is believable agent simulation rather than appropriate application of a user's preferences. In personalized response generation, BenchPreS demonstrates the importance of distinguishing applicable from inapplicable preferences \cite{yoon2026benchpres}. RP-Reasoner further treats selective memory integration as a pragmatic reasoning process \cite{feng2026rpeval}. These studies motivate an explicit decision between retrieving information and allowing it to influence the answer.

Response generation also involves choosing an appropriate conversational action. Zhang et al.\ evaluate clarification through its expected contribution to subsequent conversation turns and examine when asking a question is preferable to answering immediately \cite{zhang2025clarifying}. Self-Refine provides a general mechanism for improving an initial response through feedback and revision \cite{madaan2023selfrefine}. The two approaches address different decisions: whether further user information is needed and whether an existing answer should be revised. Neither alone establishes whether a stored preference is applicable to the current situation.

Our approach examines these decisions through an explicit representation of the current context and goal. Retrieved preferences may be applied directly, restricted to an appropriate scope, left unused for the current task, or examined through clarification when unresolved uncertainty would materially affect the answer. The framework formalizes these decisions and separates context identification, applicability assessment, and response execution, enabling errors to be traced to the stage where they arise. Our retrieval evaluation examines the selection stage, and the controlled protocol specifies how to extend this analysis to generated responses.

\section{Method}
\label{sec:method}

We investigate how persistent preferences should inform responses
when the current interaction context changes. The framework
separates context identification, preference applicability
assessment, response planning, and generation. This separation
provides an explicit interface between memory and response decisions
and supports stage-specific analysis. This section formalizes the
framework and its controlled evaluation protocol. The empirical study
in Section~\ref{sec:experiments} evaluates preference retrieval; classifier
training, representation ablations, contextual interventions, and
response-generation tests define the subsequent validation program.

\subsection{Problem Formulation}
\label{sec:problem}

Let $q_t$ denote the current request and $H_t$ the recent dialogue
available at interaction step $t$. A fixed retrieval function
returns candidate preferences:
\begin{equation}
    M_t = R(q_t,H_t).
\end{equation}
Each preference is represented as
\begin{equation}
    m_i = (p_i,b_i,e_i),
\end{equation}
where $p_i$ is the preference statement, $b_i$ contains established
applicability conditions, and $e_i$ identifies supporting
historical evidence. Unspecified conditions remain unknown.

Given $(q_t,H_t,M_t)$, the framework constructs the current context
$C_t$, produces a preference-use plan $A_t$, and generates a
response $y_t$:
\begin{align}
    C_t &= f_{\phi}(q_t,H_t), \\
    A_t &= \pi_{\theta}(q_t,C_t,M_t), \\
    y_t &= g_{\psi}(q_t,H_t,C_t,M_t,A_t).
\end{align}
The formulation separates the generation backbone $g_{\psi}$
from context identification and preference-use planning, allowing
these components to be compared with a fixed generator.

Our primary setting assumes that stored preferences remain valid.
The decision concerns their use in the current interaction rather
than their permanent revision. The controlled protocol fixes
candidate memories across methods to separate applicability decisions
from retrieval effects. An end-to-end extension additionally includes
retrieval. Section~\ref{sec:experiments} compares practical retrieval
configurations.

Algorithm~\ref{alg:pipeline} summarizes the inference procedure.
The system processes the current interaction independently and
does not require a paired context at deployment.

\begin{algorithm}[t]
\caption{Proposed Context-Conditioned Preference Use}
\label{alg:pipeline}
\begin{algorithmic}[1]
\Require Request $q$, recent dialogue $H$, representation mode $v$,
         optional fixed candidate set $M^{\mathrm{fix}}$,
         revision flag $r$
\Ensure Response $y$ and diagnostic trace $\mathcal{T}$

\If{$M^{\mathrm{fix}}$ is provided}
    \State $M \gets M^{\mathrm{fix}}$
\Else
    \State $M \gets R(q,H)$
\EndIf

\State $C \gets f_{\phi}^{(v)}(q,H)$
\State $\mathcal{K} \gets \Call{SupportedRequirements}{q,H,C}$
\State $Z \gets \emptyset$

\ForAll{$m_i=(p_i,b_i,e_i)\in M$}
    \State $\mathbf{u}_i \gets h_{\theta}(q,C,p_i,b_i,e_i)$
    \State $z_i \gets \Call{DecodeState}{\mathbf{u}_i}$
    \State $Z \gets Z \cup \{(m_i,z_i,\mathbf{u}_i)\}$
\EndFor

\State $(A,Q) \gets \Call{BuildPlan}{q,H,C,Z,\mathcal{K}}$

\If{$Q\neq\emptyset$}
    \State $y \gets \Call{ComposeClarification}{Q,q,H}$
    \State \Return $(y,\{C,Z,A,Q\})$
\EndIf

\State $E \gets \Call{SelectGenerationEvidence}{M,A}$
\State $y \gets g_{\psi}(q,H,C,E,A)$

\If{$r=\mathrm{true}$}
    \State $F \gets \Call{CheckResponse}{y,\mathcal{K},A}$
    \If{$F\neq\emptyset$}
        \State $y \gets
        \Call{ReviseOnce}{g_{\psi},y,q,H,C,E,A,F}$
    \EndIf
\EndIf

\State \Return $(y,\{C,Z,A,E\})$
\end{algorithmic}
\end{algorithm}

\subsection{Four-Dimensional Context Representation}
\label{sec:context_representation}

We represent the current context as
\begin{equation}
    C_t=(S_t,T_t,O_t,G_t),
\end{equation}
where the dimensions describe setting, topic, target, and goal.
The representation draws on explicit context modeling and
task-sensitive interpretation
\cite{dey2001context,dudy2021relevance,frank2012pragmatic}.
Its adequacy is treated as an empirical question.

\paragraph{Setting.}
$S_t$ describes the activity type and interaction environment,
such as academic correspondence, concept learning, or technical
troubleshooting.

\paragraph{Topic.}
$T_t$ identifies the content under consideration. Separating topic
from setting distinguishes interactions within the same activity
that involve different informational requirements.

\paragraph{Target.}
$O_t$ contains role--entity pairs:
\begin{equation}
    O_t=\{(r_j,o_j)\}_{j=1}^{n_t}.
\end{equation}
Roles distinguish recipients, beneficiaries, and operation
targets. For example, an email recipient and the document being
edited are represented separately.

\paragraph{Goal.}
$G_t$ specifies the intended outcome and supported success
conditions:
\begin{equation}
    G_t=(g_t,\mathcal{K}_t).
\end{equation}
The system distinguishes explicit requirements from inferred
interpretations. Historical stylistic preferences are not
automatically converted into current task requirements.

Extracted values retain links to supporting spans in $q_t$ or
$H_t$. Missing information remains unknown. Relevant details
outside the four dimensions are preserved as residual context,
allowing representation coverage to be assessed.

\subsection{Current-Context Identification}
\label{sec:context_identification}

The identification module extracts contextual information from
the current request and recent dialogue. Field descriptions
distinguish activity, content, participants, and outcomes,
following the use of semantic schemas in dialogue state tracking
\cite{lee2021schemaprompting}. The module resolves references
using available evidence and records unresolved ambiguity.

We define three representation modes for controlled analysis:
\begin{equation}
    C_t^{(v)}=
    \begin{cases}
        C_t^{\mathrm{str}}, & v=\mathrm{structured},\\
        C_t^{\mathrm{text}}, & v=\mathrm{unstructured},\\
        (C_t^{\mathrm{str}},C_t^{\mathrm{text}}),
            & v=\mathrm{hybrid}.
    \end{cases}
\end{equation}
The structured mode contains explicit dimensions and evidence
links. The unstructured mode describes the interaction in natural
language. The hybrid mode combines the fields with supplementary
context.

A representation-controlled comparison should render equivalent
human-verified information in different formats. An automatic
comparison should construct each representation from the same raw
interaction. Both require matched dialogue access and input budgets,
with computational differences reported separately.

The identification module does not create persistent preferences
or modify existing memories.

\subsection{Preference Applicability Assessment}
\label{sec:applicability}

Retrieval identifies potentially relevant preferences but does not
establish whether they should influence the response
\cite{yoon2026benchpres,feng2026rpeval}. We assess each candidate
using
\begin{equation}
    \mathbf{u}_i
    =h_{\theta}(q_t,C_t,p_i,b_i,e_i),
\end{equation}
where $\mathbf{u}_i$ is a probability distribution over
\begin{equation}
    z_i\in
    \{\mathrm{full},\mathrm{partial},
      \mathrm{inapplicable},\mathrm{unresolved}\}.
\end{equation}

Full applicability permits using the preference under the current
requirements. Partial applicability requires a supported
restriction on its realization. Inapplicability excludes the
preference from current response guidance. Unresolved applicability
indicates insufficient evidence for a reliable decision.

One possible implementation is a text-pair classifier, with the
current interaction on one side and the preference with its
supporting evidence on the other. Such a classifier could be trained
using independently annotated applicability judgments:
\begin{equation}
    \mathcal{L}_{\mathrm{app}}
    =-\sum_{(x_i,z_i)\in\mathcal{D}_{\mathrm{train}}}
      \log P_{\theta}(z_i\mid x_i).
\end{equation}
Under this proposed training protocol, partial-applicability
annotations should include the supported restriction. Uncertain
cases should not automatically be labeled inapplicable.

A controlled study should hold the classifier architecture and
training budget fixed across representation comparisons, select
any thresholds on validation data, and group data partitions by
user and source history. These controls would prevent related
contextual variants from crossing training and evaluation boundaries.

\subsection{Context-Conditioned Response Planning}
\label{sec:planning}

The planner converts applicability states into response actions:
\begin{equation}
    a_i=(\alpha_i,\rho_i),
\end{equation}
where $\alpha_i$ is the action and $\rho_i$ specifies its intended
realization. The action set is
\begin{equation}
    \alpha_i\in
    \{\mathrm{apply},\mathrm{restrict},
      \mathrm{omit},\mathrm{clarify}\}.
\end{equation}

Application specifies how an applicable preference should appear
in the answer. Restriction retains a compatible realization while
respecting current requirements. Omission excludes a preference
from current guidance without invalidating the stored memory.
Clarification requests information needed to resolve a
consequential ambiguity.

Algorithm~\ref{alg:planning} operationalizes these decisions.
Restrictions must be supported by the current interaction or
established preference conditions. If no supported restriction
can be identified, the planner treats applicability as unresolved
rather than inventing a compromise.

\begin{algorithm}[t]
\caption{Proposed Preference-Use Planning}
\label{alg:planning}
\begin{algorithmic}[1]
\Require Request $q$, dialogue $H$, context $C$,
         applicability records $Z$, task requirements $\mathcal{K}$
\Ensure Preference-use plan $A$ and clarification needs $Q$

\State $A\gets\emptyset$; $Q\gets\emptyset$

\ForAll{$(m_i,z_i,\mathbf{u}_i)\in Z$}

    \If{$z_i=\mathrm{full}$}
        \State $\rho_i\gets
        \Call{SpecifyRealization}{m_i,C,\mathcal{K}}$
        \State $a_i\gets(\mathrm{apply},\rho_i)$

    \ElsIf{$z_i=\mathrm{partial}$}
        \State $\rho_i\gets
        \Call{FindSupportedRestriction}{m_i,q,H,C}$
        \If{$\rho_i$ is supported}
            \State $a_i\gets(\mathrm{restrict},\rho_i)$
        \Else
            \State $z_i\gets\mathrm{unresolved}$
        \EndIf

    \ElsIf{$z_i=\mathrm{inapplicable}$}
        \State $a_i\gets(\mathrm{omit},\emptyset)$
    \EndIf

    \If{$z_i=\mathrm{unresolved}$}
        \State $d_i\gets
        \Call{IdentifyMissingCondition}{m_i,q,H,C}$
        \State $b_i\gets
        \Call{AssessDecisionImpact}{d_i,m_i,C,\mathcal{K}}$
        \If{$b_i=\mathrm{material}$ and
            $d_i$ cannot be resolved from $q,H$}
            \State $a_i\gets(\mathrm{clarify},d_i)$
            \State $Q\gets Q\cup\{d_i\}$
        \Else
            \State $a_i\gets(\mathrm{omit},\emptyset)$
        \EndIf
    \EndIf

    \State $A\gets A\cup\{(m_i,a_i)\}$
\EndFor

\State $(A,Q)\gets
\Call{ResolveConflicts}{A,Q,q,H,C,\mathcal{K}}$
\State $Q\gets\Call{MergeClarificationNeeds}{Q}$
\State \Return $(A,Q)$
\end{algorithmic}
\end{algorithm}

\textsc{AssessDecisionImpact} examines whether plausible
interpretations of the missing condition imply materially
different task-relevant responses. This follows the principle of
evaluating clarification through its contribution to subsequent
conversation \cite{zhang2025clarifying}. Uncertainty alone does
not trigger a question. If the task can be completed without
imposing the uncertain preference, the system proceeds using
supported information.

\textsc{ResolveConflicts} checks whether the proposed preference
realizations are jointly compatible with current explicit
instructions and with one another. It uses established scope
conditions and evidence to resolve conflicts. Unresolved,
consequential conflicts enter the clarification procedure;
nonessential conflicting guidance is omitted. Multiple
clarification needs are consolidated to avoid asking repetitive
questions.

A representation comparison should use the same planner backbone
and instructions. Its error analysis should separately assess
evidence grounding and conflict resolution.

\subsection{Response Generation and Verification}
\label{sec:generation}

The generator receives the interaction, context, selected evidence,
and preference-use plan. Omitted preferences are excluded from
positive guidance. Restricted preferences are supplied with their
permitted realizations.

Verification separates task completion from plan execution:
\begin{equation}
    V(y_t)=
    \bigl(
       V_{\mathrm{task}}(y_t,\mathcal{K}_t),
       V_{\mathrm{pref}}(y_t,A_t)
    \bigr).
\end{equation}
This distinction addresses the gap between recalling preferences
and acting on them \cite{feng2026knowact}.

In a generation evaluation, requirements admitting deterministic
checks should be evaluated programmatically, and semantic
requirements should use independently specified rubrics. Reference
requirements and appropriate preference-use judgments must be
established independently of the generated plan, so that an
incorrect plan cannot define its own success.

A verification-assisted variant permits one revision using
identified failures as feedback, as shown in
Algorithm~\ref{alg:pipeline}. Because refinement can improve
generation independently of contextual modeling
\cite{madaan2023selfrefine}, evaluating this variant would require
a general refinement baseline under the same generation-call budget.
Revision is not required by the base framework.

When clarification is selected, the system returns a targeted
question. The evaluation protocol scores clarification
appropriateness rather than automatically counting such an output
as task completion. Goal fulfillment would require a standardized
follow-up when a continuation is available.

\begin{algorithm}[!t]
\caption{Proposed Paired Evaluation of Contextual Adjustment}
\label{alg:paired_evaluation}
\begin{algorithmic}[1]
\Require Paired dataset $\mathcal{D}$, inference system $F$
\Ensure Adjustment score $J_{\mathrm{change}}$,
         stability score $J_{\mathrm{stable}}$,
         response-level records $\mathcal{B}$

\State $\mathcal{S}_{\mathrm{change}}\gets\emptyset$
\State $\mathcal{S}_{\mathrm{stable}}\gets\emptyset$
\State $\mathcal{B}\gets\emptyset$

\ForAll{$\xi_j\in\mathcal{D}$}
    \ForAll{$k\in\{a,b\}$}
        \State $(y_j^k,\mathcal{T}_j^k)
        \gets F(x_j^k,M_j)$
        \State $\widehat{a}_j^k
        \gets\Call{GetFocalDecision}{\mathcal{T}_j^k,p_j}$
        \State $c_j^k\gets
        \Call{AcceptableDecision}{
        \widehat{a}_j^k,\mathcal{A}_j^k}$
        \State $b_j^k\gets
        \Call{EvaluateResponse}{
        y_j^k,x_j^k,\mathcal{A}_j^k}$
    \EndFor

    \If{$\ell_j=\mathrm{change}$}
        \State $r_j\gets
        \Call{AppropriateAdjustment}{
        \widehat{a}_j^a,\widehat{a}_j^b,\xi_j}$
        \State $\mathcal{S}_{\mathrm{change}}
        \gets\mathcal{S}_{\mathrm{change}}
        \cup\{c_j^a c_j^b r_j\}$
    \Else
        \State $r_j\gets
        \Call{StrategyEquivalent}{
        \widehat{a}_j^a,\widehat{a}_j^b}$
        \State $\mathcal{S}_{\mathrm{stable}}
        \gets\mathcal{S}_{\mathrm{stable}}
        \cup\{c_j^a c_j^b r_j\}$
    \EndIf

    \State $\mathcal{B}\gets
    \mathcal{B}\cup\{(b_j^a,b_j^b,\mathcal{T}_j^a,\mathcal{T}_j^b)\}$
\EndFor

\State $J_{\mathrm{change}}
\gets\Call{Mean}{\mathcal{S}_{\mathrm{change}}}$
\State $J_{\mathrm{stable}}
\gets\Call{Mean}{\mathcal{S}_{\mathrm{stable}}}$
\State \Return
$(J_{\mathrm{change}},J_{\mathrm{stable}},\mathcal{B})$
\end{algorithmic}
\end{algorithm}

\subsection{Paired Evaluation of Contextual Adjustment}
\label{sec:paired_evaluation}

A contextual contrast is represented as
\begin{equation}
    \xi_j=
    (p_j,M_j,x_j^{a},x_j^{b},
     \mathcal{A}_j^{a},\mathcal{A}_j^{b},\ell_j),
\end{equation}
where $x_j^{k}=(q_j^{k},H_j^{k})$ is an interaction,
$\mathcal{A}_j^{k}$ contains acceptable reference decisions, and
$\ell_j$ specifies whether the contextual change warrants a
different preference-use strategy. The focal preference $p_j$
remains valid in both interactions, and $M_j$ is shared.

Consequential pairs require an appropriate strategy adjustment.
Non-consequential pairs require strategy stability while allowing
ordinary differences in wording. Acceptable decision sets allow
multiple valid realizations rather than imposing a single
reference response.

Algorithm~\ref{alg:paired_evaluation} specifies a proposed test of
both conditions. Each interaction is processed independently,
with the paired counterpart and change label withheld from the
system. Figure~\ref{fig:paired_gain} instead compares retrieval
configurations on common instances.

Decision correctness and strategy relations are assessed at the
level of preference use, including the scope of any restriction.
Different action labels are not required when two appropriate
restrictions differ meaningfully. Conversely, different wording
does not constitute a strategy change.

Where possible, controlled contrasts should vary one contextual
dimension at a time. Human review should check whether an intended
single-dimensional intervention also changes other dimensions.
Multi-dimensional changes should be evaluated separately.

A complete evaluation should report context identification
quality, applicability classification, plan-response consistency,
goal fulfillment, preference misuse, clarification frequency, and
computational cost alongside paired decision scores. Persistent
memory should remain unchanged between paired interactions to avoid
order effects.

\section{Experiments}
\label{sec:experiments}

\subsection{Experimental Setup}

We examine whether contextual information improves preference selection by comparing raw memory, evidence-based preference retrieval, scene-guided preference retrieval, and raw memory with context-only retrieval. The last configuration identifies context on the current-request side without representing preferences through the four dimensions. Evidence-based and scene-guided retrieval use the same snapshot of eligible memories. However, the available report does not establish identical candidate rankings, selection budgets, or reasoning procedures, so we interpret their differences as configuration-level comparisons.

\subsection{Data and Metrics}

The evaluation uses saved retrieval outputs for 756 CUPID instances. Raw memories originate from historical interaction evidence rather than reference task answers. We assess preference-inference precision, recall, and F1 using an adapted CUPID bidirectional-coverage protocol, with checklist-based diagnostics of contradiction and cross-context mismatch. Preference-inference metrics are micro-averaged and diagnostics are macro-averaged. Diagnostic scores cover 755 instances for context-only retrieval and 756 for the remaining configurations. 

\subsection{Raw Memory: Historical Access and Preference Selection}

\begin{figure}[!t]
\centering
\includegraphics[width=0.8\linewidth]{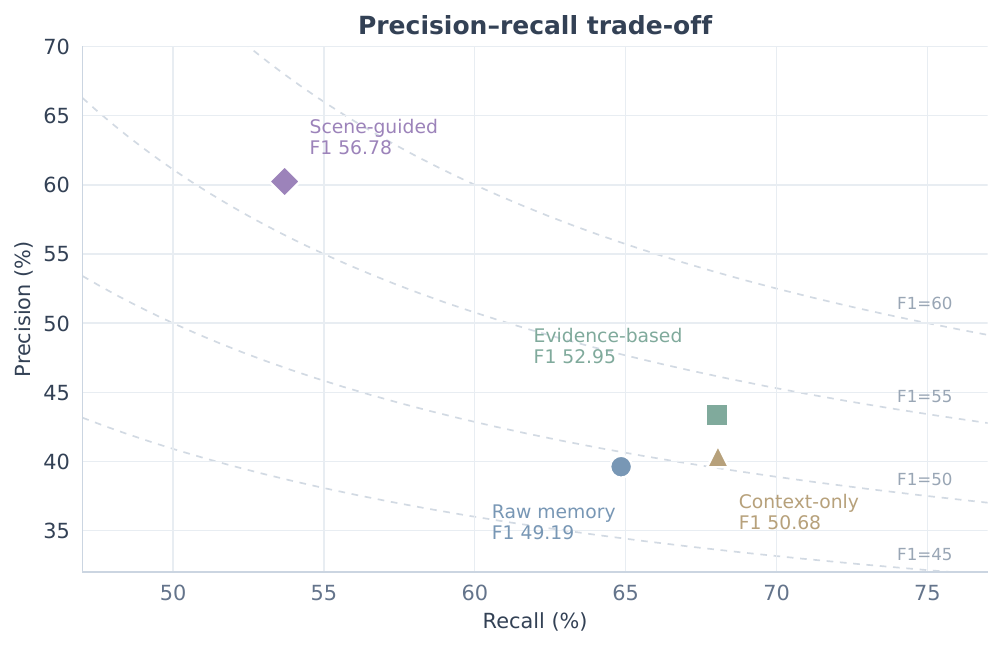}
\caption{Precision--recall results for four configurations. Annotations report F1; dashed curves are reference F1 contours. Context-only denotes raw-memory retrieval using current-context identification without four-dimensional preference representations.}
\label{fig:pr_tradeoff}
\end{figure}

Figure~\ref{fig:pr_tradeoff} shows that raw memory achieves higher recall than precision: it retains a range of relevant preference information but remains limited in selecting applicable preferences. Its lowest F1 among the four configurations indicates that access to raw historical evidence alone is insufficient for strong overall preference inference. At the same time, Figure~\ref{fig:context_errors} shows that it has the lowest contradiction rate. Its limitations should therefore not be reduced to unreliable content; consistency of historical evidence and selection quality for the current task require separate assessment. This baseline motivates examining the contribution of current-context identification.

\subsection{Current-Context Identification Improves Preference Inference}

Adding current-context identification to raw memory improves precision, recall, and F1. This pattern supports the practical value of contextual cues: using information about the current request yields better overall performance than accessing historical memory alone. Nevertheless, the precision improvement is modest, and neither diagnostic in Figure~\ref{fig:context_errors} improves consistently with the inference scores. The combination of stronger inference scores and mixed diagnostic changes points to complementary roles for current-context identification and preference-applicability assessment.

\subsection{Scene-Guided Preference Selection: Higher Precision with Reduced Coverage}

Scene-guided preference retrieval achieves the highest precision and F1 in Figure~\ref{fig:pr_tradeoff}. In this evaluation, using the current scene to assess and select preferences provides stronger overall performance than adding current-context identification to raw-memory retrieval alone. Evidence-based retrieval also improves over raw memory, making it a useful alternative for preference selection. Its lower precision than scene-guided retrieval nevertheless highlights the distinct roles of evidence support and contextual applicability.

\begin{figure}[!t]
\centering
\includegraphics[width=0.8\linewidth]{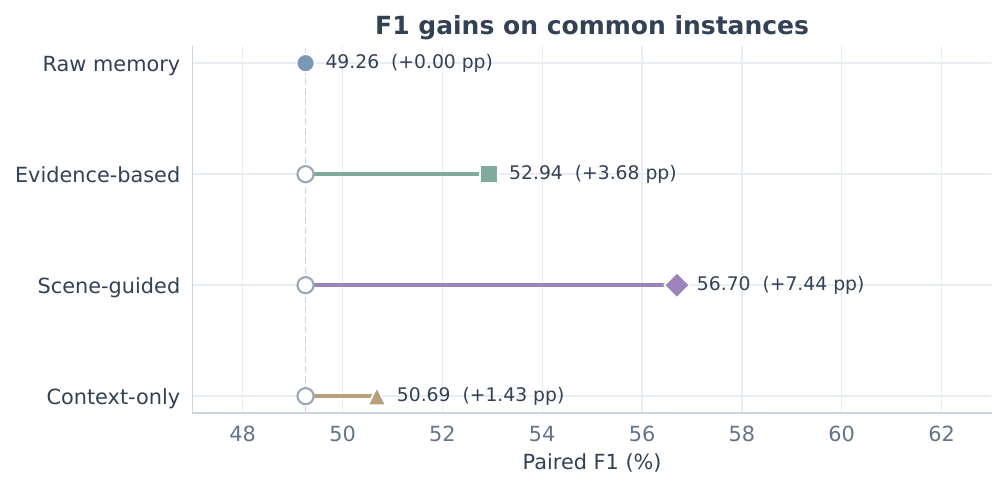}
\caption{F1 gains on 755 common scored instances. Open gray circles mark the raw-memory baseline. Connecting segments indicate descriptive differences, not confidence intervals.}
\label{fig:paired_gain}
\end{figure}

Figure~\ref{fig:paired_gain} further compares F1 gains over raw memory on the common scored subset. Context-only retrieval yields a modest improvement, whereas scene-guided preference retrieval produces a larger gain. The overall advantage observed in Figure~\ref{fig:pr_tradeoff} therefore also appears on the common subset. The common-instance analysis corroborates the overall ranking and the larger F1 gain from scene-guided selection.

\subsection{The Cost of Selectivity: A Remaining Coverage Trade-off}

The advantage of scene-guided retrieval does not come from simultaneous improvements in precision and recall. Its recall is lower than that of all three alternatives, indicating that greater selectivity comes with narrower coverage. The results support improved overall preference selection, but do not establish that every excluded preference is inapplicable. Further evaluation should distinguish appropriate suppression from over-filtering and test whether restricted application can retain partially applicable guidance. 

\subsection{Contextual Diagnostics: Less Contamination, Separate Consistency Checks}

\begin{figure}[!t]
\centering
\includegraphics[width=0.8\linewidth]{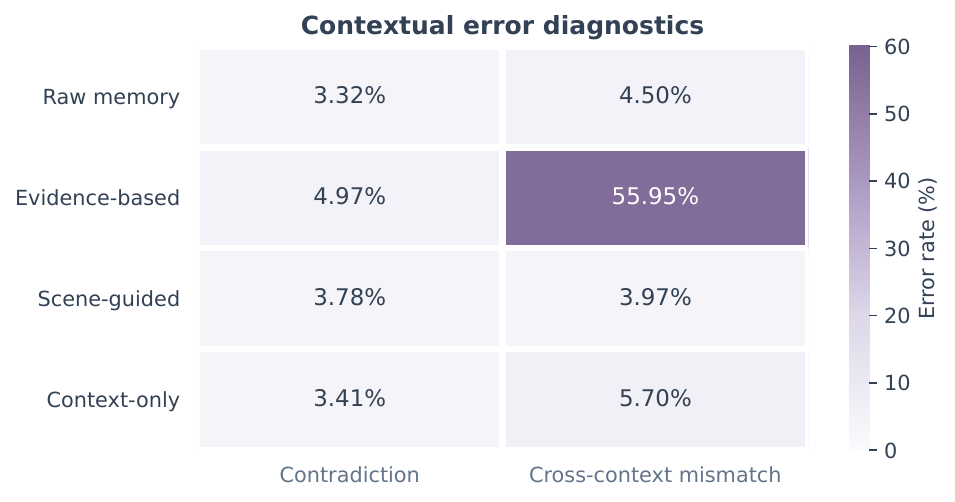}
\caption{Contextual error diagnostics on a shared color scale. Darker shading indicates higher error rates. Diagnostics concern candidate content rather than generated responses.}
\label{fig:context_errors}
\end{figure}

Figure~\ref{fig:context_errors} further shows that scene-guided retrieval has the lowest cross-context mismatch rate. Together with its higher precision, this pattern supports the value of assessing contextual applicability. Evidence-based retrieval instead improves preference inference while exhibiting substantial cross-context contamination, suggesting that an evidence-supported preference can still be imported into an unsuitable task. However, scene-guided retrieval does not have the lowest contradiction rate, so applicability filtering cannot replace content-consistency checks. 

\subsection{Overall Assessment: Effectiveness at the Retrieval Stage}

The findings provide a progressive account: raw memory supplies historical evidence, current-context identification improves preference inference, and scene-guided selection delivers the best precision, F1, and cross-context mismatch scores among the evaluated configurations. The common-instance analysis confirms the same F1 ranking. Together, these results establish the practical value of contextual guidance for preference retrieval and identify coverage as the central remaining trade-off. They support an explicit applicability stage between access to historical memory and its use in personalized assistance.

\section{Discussion}
\label{sec:discussion}

\paragraph{Contextual applicability strengthens preference selection.}
The retrieval evaluation shows a clear benefit from scene-guided
preference selection. Precision reaches 60.24\% and F1 reaches
56.78\%, improving over raw memory by 20.62 and 7.59 percentage
points, respectively. The advantage persists on the 755 common
scored instances in Figure~\ref{fig:paired_gain}. Scene-guided retrieval
also achieves the lowest cross-context mismatch rate in the LLM-based
diagnostics. These findings support treating contextual applicability
as an explicit retrieval objective: historical evidence establishes
what a user has expressed, while the current recipient and goal help
determine which preferences are useful now. The four-dimensional
schema organizes this relationship through fields that can be
inspected and connected to supporting evidence.

\paragraph{Balancing selectivity, coverage, and consistency.}
Scene-guided retrieval prioritizes more applicable preference content,
with a corresponding reduction in recall. This trade-off suggests
that applicability decisions should extend beyond a binary choice
between applying and discarding a preference. Restricted application
offers a way to retain useful guidance while respecting the current
task, such as moving detailed explanations after urgent action steps.
The diagnostic rankings further distinguish selection from consistency:
scene-guided retrieval has the lowest cross-context mismatch rate,
whereas raw memory has the lowest contradiction rate
(Figure~\ref{fig:context_errors}). A practical memory pipeline should
therefore combine contextual selection with evidence and consistency
checks. Preference-level analysis of retained and omitted items can
help distinguish appropriate suppression from avoidable coverage loss.

\paragraph{An explicit interface from memory to response decisions.}
The framework links historical scopes, current context, and four
preference-use actions within one representation. This separation
provides a useful basis for tracing errors to context identification,
applicability assessment, or response execution. The generation
interface also turns a general preference into task-specific guidance,
including supported restrictions and targeted clarification when an
unresolved condition matters. This design addresses the distinction
between recalling preferences and acting on them
\cite{feng2026knowact,dey2026adaptive}. The paired contextual protocol
extends this analysis to both warranted strategy adjustments and
appropriate stability, offering a structured path from retrieval
evaluation to behavioral evaluation.

\paragraph{Scope and next steps.}
The present evidence comes from saved retrieval outputs under an
adapted CUPID protocol. The comparisons establish differences between
retrieval configurations; controlled ablations with fixed memories,
models, and budgets are the next step for attributing gains to
individual context dimensions. The generation and paired-intervention
protocols likewise await response-level validation. Human checks of
the LLM-based diagnostics, common-instance treatment of the single
missing context-only score, and repeated runs would strengthen the
evaluation. Exact model and judge identifiers, prompts, retrieval
settings, and scoring instructions are needed for independent
replication. Extending the study across models and domains will
further clarify where contextual selectivity offers the largest
benefit and how to preserve useful preference coverage.

\section{Conclusion}
\label{sec:conclusion}

We introduced a framework for contextual preference applicability
in LLM agents, using setting, topic, target, and goal to connect
historical preference scopes with the current interaction. The
framework formalizes applicability states, preference-use actions,
and the interface between retrieval and response planning. In a
756-instance CUPID retrieval evaluation, scene-guided selection
achieves the highest precision and F1 among four configurations:
60.24\% and 56.78\%, respectively, improving over raw memory by
20.62 and 7.59 percentage points. It also achieves the lowest
cross-context mismatch rate in LLM-based diagnostics. These results
demonstrate the effectiveness of scene-guided preference selection
in the evaluated retrieval setting and identify a clear trade-off
between contextual selectivity and recall.

Contextual applicability provides an explicit bridge between
remembering a user's preferences and deciding how they should inform
the current task. The four-dimensional schema and accompanying
algorithms provide a foundation for this process, while the retrieval
results establish its practical motivation. Further work will isolate
the contribution of each dimension and extend the evaluation to
preference-use decisions and generated responses.

\section*{Acknowledgments}
We thank RedBear for supporting this research.

\bibliographystyle{unsrt}  
\bibliography{references}

\end{document}